\documentclass[10pt,twocolumn,letterpaper]{article}
\PassOptionsToPackage{dvipsnames,table}{xcolor}
\usepackage[pagenumbers]{cvpr}
\usepackage{mathtools}
\usepackage{placeins}
\usepackage{microtype}
\usepackage{needspace}
\definecolor{myblue}{RGB}{96,149,238}
\definecolor{linkblue}{rgb}{0.16,0.38,0.64}
\usepackage[breaklinks,colorlinks,allcolors=linkblue]{hyperref}
\newcommand{\method}{\mbox{ED-WAM}\xspace}
\newcommand{\Ahat}{\widehat{A}}
\newcommand{\ind}{\mathbb{I}}
\newcommand{\SO}{\mathrm{SO}(3)}
\DeclareMathOperator{\clip}{clip}

\title{ED-WAM: \underline{E}xecution-Aware Adaptive \underline{D}enoising\\for \underline{W}orld \underline{A}ction \underline{M}odels}
\newcommand{\AuthorNames}{Hongbo Gao, Sifan Zhou, Ao Li, Yicheng Tang, Yumeng Ji, Zefan Feng, Yang Jianing, Chenyang Ma, Hanbin Zhao, Zhi Tao, Fengyu Yang}
\definecolor{projectblue}{RGB}{66,126,172}
\newcommand{\projecturl}{https://dammongao.github.io/ed-wam/}
\author{%
  Hongbo Gao\textsuperscript{1,2},\enspace Sifan Zhou\textsuperscript{1*},\enspace Ao Li\textsuperscript{1,3},\enspace Yicheng Tang\textsuperscript{1,4},\enspace Yumeng Ji\textsuperscript{1,4},\enspace Zefan Feng\textsuperscript{1,2},\\[1pt]
  Yang Jianing\textsuperscript{1,3},\enspace Chenyang Ma\textsuperscript{5},\enspace Hanbin Zhao\textsuperscript{6},\enspace Zhi Tao\textsuperscript{1},\enspace Fengyu Yang\textsuperscript{1}\\[3pt]
  {\normalsize \textsuperscript{1}UNIX AI\quad \textsuperscript{2}Harbin Institute of Technology\quad \textsuperscript{3}Xi'an Jiaotong University\quad \textsuperscript{4}Shanghai Jiao Tong University}\\[-1pt]
  {\normalsize \textsuperscript{5}Department of Computer Science, University of Oxford\quad \textsuperscript{6}Zhejiang University}\\[1pt]
  {\normalsize Project Page: \href{\projecturl}{\textcolor{projectblue}{\texttt{\projecturl}}}\quad \textsuperscript{*}Corresponding author: \href{mailto:sifanjay@gmail.com}{\textcolor{projectblue}{\texttt{sifanjay@gmail.com}}}}%
}
\makeatletter
\patchcmd{\@maketitle}{\Large}{\LARGE}{}{}
\patchcmd{\@maketitle}{\vskip .375in}{\vskip .14in}{}{}
\patchcmd{\@maketitle}{\vspace*{12pt}}{\vspace*{1pt}}{}{}
\patchcmd{\@maketitle}{\vspace*{24pt}}{\vspace*{7pt}}{}{}
\makeatother
\hypersetup{
  pdftitle={ED-WAM: Execution-Aware Adaptive Denoising for World Action Models},
  pdfauthor={\AuthorNames}
}

\makeatletter
\g@addto@macro\@maketitle{%
  \vspace{-7pt}%
  \noindent\begin{minipage}{\textwidth}
  \captionsetup{type=figure}
  \centering
  \includegraphics[width=\textwidth]{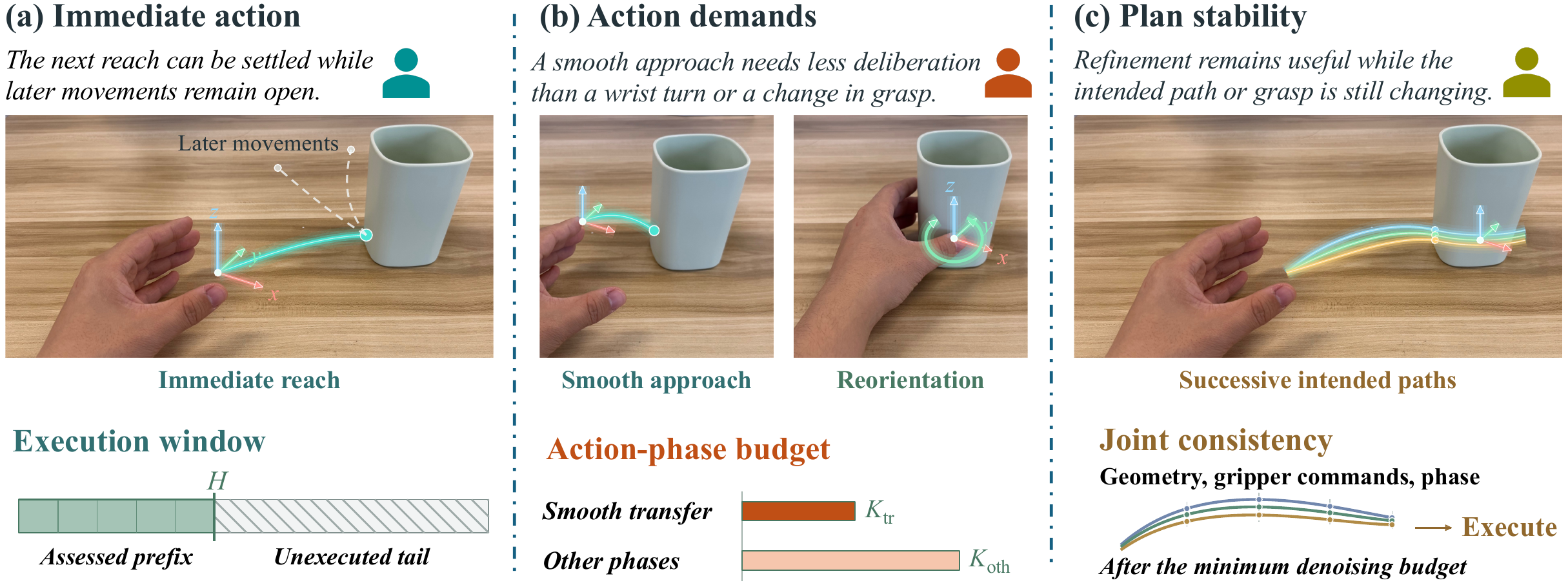}
  \caption{\textbf{From human manipulation intuition to adaptive denoising.} Taking a cup as an illustrative example, \method translates three design intuitions into inference choices: (a) focus on the imminent action by assessing the execution window; (b) retain a minimum denoising budget determined by the action phase; (c) permit commitment when recent predictions agree on geometry, gripper commands, and action phase. The joint gate applies this agreement together with the minimum budget.}
  \label{fig:motivation}
  \end{minipage}\par
  \vspace{6pt}%
}
\makeatother

\begin{document}
\raggedbottom
\maketitle
\begin{abstract}
\setlength{\baselineskip}{11.2pt}%
World action models generate action sequences through iterative denoising, but fixed inference budgets do not account for how the imminent actions evolve during refinement. We introduce ED-WAM, an execution-aware adaptive denoising method that accelerates Fast-WAM without retraining the base network. Within the actions scheduled before the next observation, ED-WAM compares end-effector geometry, gripper commands, and action phases across recent predictions. Phase-dependent minimum budgets constrain when this agreement can trigger an early exit. A lightweight residual correction then reuses denoising history to approximate omitted refinement, with offline-fitted coefficients and no additional action-network evaluations. The method retains full visual conditioning and the original denoising schedule prefix. Compared with Fast-WAM, ED-WAM achieves $1.7\times$ and $3.5\times$ speedups in mean whole-policy inference on LIBERO and RoboTwin 2.0, respectively, without reducing average success rates.\par
\end{abstract}

\section{Introduction}
\label{sec:introduction}

World action models (WAMs) combine action learning with video modeling to exploit predictive visual representations for robot control~\cite{bi2026motus,li2026lingbotva}. Efficient deployment requires reducing action-generation latency while retaining task success. Fast-WAM~\cite{yuan2026fastwam} removes future video generation at inference, but action generation still requires iterative denoising. Its fixed budget assigns the same number of network evaluations to every action chunk, regardless of how the predicted actions evolve. We investigate how this intermediate prediction history can guide computation allocation without retraining the base network.

Our design draws inspiration from a practical intuition about human manipulation: settle the next action, devote refinement to its demands, and commit when the action plan becomes stable. Consider reaching for a cup. The immediate reach can be specified before all later movements are settled. A smooth approach can invite an earlier commitment than a maneuver involving wrist reorientation or a change in grasp. If further deliberation still changes the intended path or grasp decision, there is reason to keep refining it. Figure~\ref{fig:motivation} maps this intuition to three inference choices: \emph{which actions to assess}, \emph{how much refinement to retain}, and \emph{what agreement permits an early exit}.

Existing methods reduce generative inference costs through numerical integration, feature reuse, or adaptive computation. DPM-Solver and UniPC improve sampling efficiency through dedicated numerical updates~\cite{lu2022dpmsolver,zhao2023unipc}, while DeepCache and TeaCache reuse computation across denoising steps~\cite{ma2024deepcache,liu2025teacache}. For robot policies, AdaFlow adapts integration steps using conditional variance~\cite{hu2024adaflow}, and ELASTIC learns compute allocation over a frozen controller~\cite{li2026elastic}. We ask a complementary question: when have the actions scheduled for execution become stable enough to end refinement? Our approach answers this using existing action predictions, retaining the pretrained network and original denoising schedule prefix.

\begin{figure*}[t]
\centering
\includegraphics[width=\textwidth]{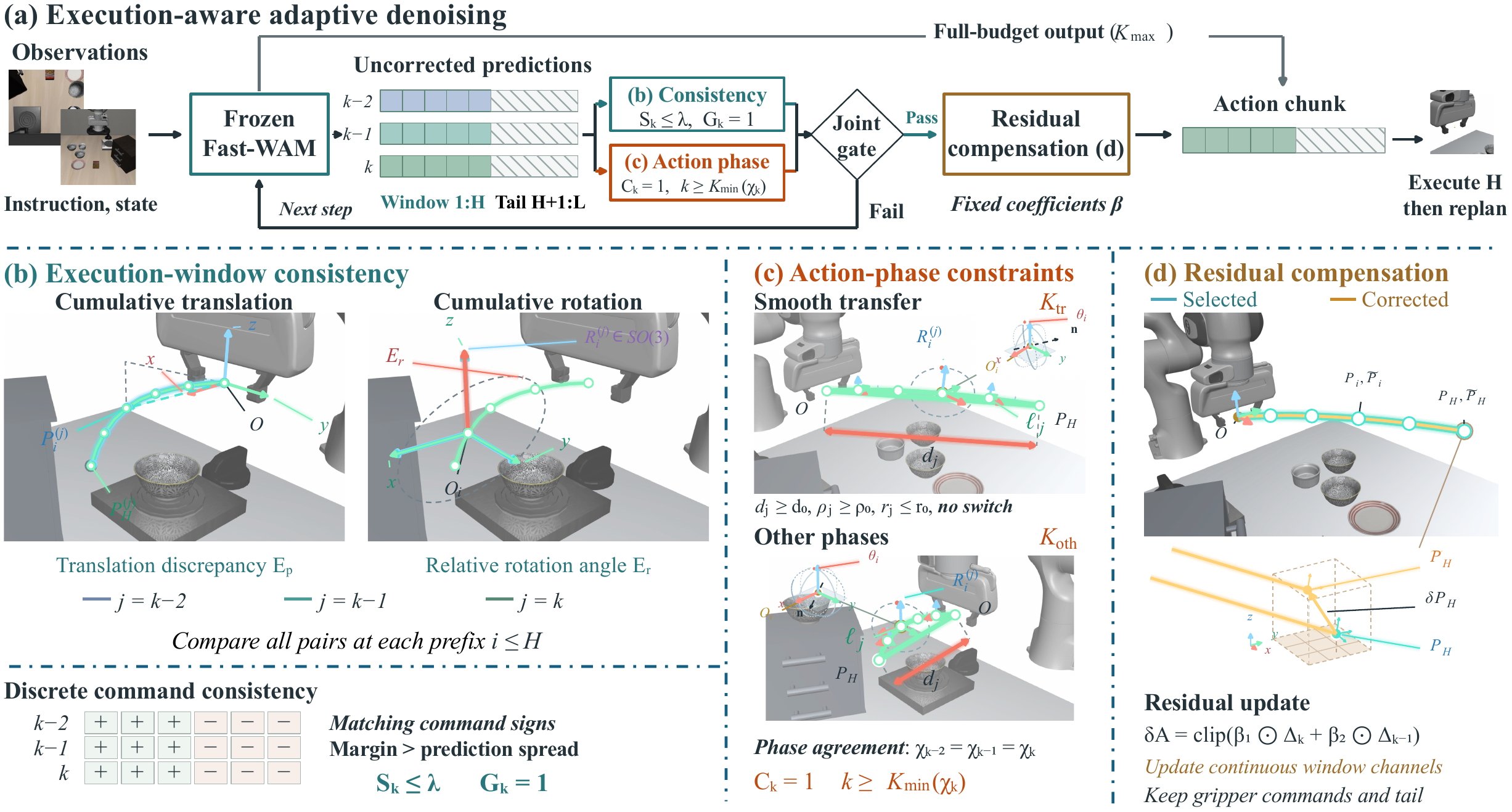}
\caption{\textbf{ED-WAM overview.} (a) Uncorrected predictions feed the consistency test in (b) and the phase constraints in (c). An early exit requires both tests to pass. (b) For LIBERO, the window is assessed through cumulative translation, cumulative rotation, and discrete command agreement. (c) The phase determines the minimum denoising budget and must agree across recent predictions. (d) Residual compensation uses two prediction differences to update continuous window channels. Gripper commands and the tail remain unchanged. Full-budget inference bypasses compensation. The threshold and residual coefficients are calibrated offline.}
\label{fig:method-overview}
\end{figure*}

\method implements the three choices through an execution window, action-phase constraints, and a joint consistency gate (Figure~\ref{fig:method-overview}). First, an action-chunk policy executes only a prefix before observing and replanning~\cite{chi2023diffusionpolicy}. This prefix defines the next \emph{execution window} and the scope of our stopping decision, even though every network evaluation still predicts the full chunk. Second, displacement, path straightness, rotation, and gripper changes define an \emph{action phase}. Smooth-transfer windows receive a lower minimum denoising budget than other windows. Third, the latest predictions must agree on the actions scheduled for execution. We measure \emph{geometric consistency} along the window, using composed motion increments or forward-kinematic poses according to the action representation. Comparing intermediate positions avoids relying on endpoint agreement alone. Gripper agreement checks discrete decisions, while phase agreement determines the applicable minimum budget. An early exit requires all these conditions to hold.

Local agreement does not ensure equality with the full-budget output. To address the refinement omitted by early stopping, \method applies a compact residual compensation using two consecutive prediction differences. Its coefficients are fitted offline against the same frozen model's full-budget outputs. Compensation follows the stopping decision and adds no action-network evaluations. Thus, existing denoising history supports both deciding when to stop and refining the selected output. Full visual conditioning is retained, and calls that do not pass the gate complete the original solve.

We instantiate \method on Fast-WAM and evaluate on LIBERO~\cite{liu2023libero} and RoboTwin 2.0~\cite{chen2026robotwin2}. On LIBERO, \method achieves 97.1\% average success versus 97.0\% for our same-protocol Fast-WAM reproduction over 2,000 episodes per method. Our complete implementation reduces mean whole-policy latency from 121.4 to 73.6\,ms ($1.7\times$) in paired LIBERO measurements. On RoboTwin 2.0, using independently fitted residual coefficients for that benchmark, \method achieves 91.4\% overall success across 10,000 episodes versus 91.4\% for Fast-WAM. Mean whole-policy latency decreases from 487.8 to 138.0\,ms, a $3.5\times$ speedup. Our contributions are as follows:
\begin{itemize}[leftmargin=*,itemsep=2pt,topsep=3pt]
    \item An execution-aware adaptive denoising gate that turns the next execution window, action-phase-dependent minimum budgets, and agreement among recent predictions into a joint stopping rule.
    \item A compact residual compensation that reuses denoising history to approximate omitted refinement, with offline coefficient fitting and no base-network retraining or additional online action-network evaluations.
    \item A complete policy implementation with comparable aggregate success on LIBERO and RoboTwin 2.0, and mean whole-policy speedups of $1.7\times$ on LIBERO and $3.5\times$ on RoboTwin 2.0.
\end{itemize}

\section{Related Work}
\label{sec:related-work}

\paragraph{Generalist robot policies.}
Large-scale robot learning combines diverse demonstrations with transferable visual and language representations. RT-1 studies scalable instruction-conditioned control~\cite{brohan2023rt1}, while PaLM-E grounds a multimodal language model in embodied observations~\cite{driess2023palme}. RT-2 transfers web knowledge into action prediction~\cite{zitkovich2023rt2}. Octo and OpenVLA provide open generalist policies that can be adapted to different robot setups~\cite{ghosh2024octo,kim2024openvla}. Flow-based policies extend this direction to continuous action generation: $\pi_0$ combines a vision-language backbone with a flow action expert~\cite{black2025pi0}, and $\pi_{0.5}$ uses heterogeneous co-training for broader generalization~\cite{black2025pi05}. These advances improve policy capability; our focus is the inference budget of an already trained policy.

\paragraph{Generative actions and world models.}
Diffusion and flow formulations generate samples through iterative refinement~\cite{ho2020ddpm,song2021sde,lipman2023flowmatching}. Diffusion Policy applies conditional denoising to action sequences~\cite{chi2023diffusionpolicy}; DP3 adds compact point-cloud conditioning~\cite{ze2024dp3}, and RDT-1B scales diffusion transformers for bimanual manipulation~\cite{liu2025rdt}. Action chunking also underlies ACT~\cite{zhao2023act}, motivating a distinction between a predicted sequence and the portion executed before replanning. Video-based approaches connect visual prediction to control: UniPi extracts actions from text-conditioned video plans~\cite{du2023unipi}, and GR-1 jointly predicts actions and future images after video pretraining~\cite{wu2024gr1}. Motus unifies latent action and world modeling~\cite{bi2026motus}, while CauVA (LingBot-VA) jointly models visual frames and actions causally~\cite{li2026lingbotva}. Fast-WAM retains video co-training but removes future video generation at inference~\cite{yuan2026fastwam}. \method adapts its remaining action-denoising computation using the imminent execution window.

\paragraph{Efficient multi-step inference.}
DDIM enables accelerated sampling under the diffusion training objective~\cite{song2021ddim}; Improved DDPM reduces sampling cost through learned reverse-process variances~\cite{nichol2021improved}. EDM studies the effects of parameterization and numerical sampling choices~\cite{karras2022edm}. PNDM transfers numerical integration ideas to diffusion sampling~\cite{liu2022pndm}, DPM-Solver exploits the diffusion ODE structure~\cite{lu2022dpmsolver}, and UniPC combines high-order prediction with correction that adds no network evaluations~\cite{zhao2023unipc}. Another line reduces redundant network computation: DeepCache reuses high-level features~\cite{ma2024deepcache}, while TeaCache estimates changes in model outputs to guide caching~\cite{liu2025teacache}. These methods address numerical approximation or feature redundancy. \method instead assesses whether further refinement changes the actions about to be executed. Its residual compensation uses clean-action prediction differences after an early exit; it does not replace the original solver updates before that exit.

\paragraph{Adaptive inference budgets.}
AdaFlow connects conditional variance to integration error and adapts step sizes at inference~\cite{hu2024adaflow}. ELASTIC learns a meta-policy that allocates sequential denoising depth and parallel candidate samples through reinforcement learning~\cite{li2026elastic}. \method ties computation to end-effector geometric agreement within the execution window. Agreement on discrete gripper commands and action phase, together with a phase-dependent minimum budget, constrains the exit decision. The gate uses the prediction history already available within the solve, with offline threshold calibration and no learned online scheduler. History-based residual compensation then approximates the omitted refinement without additional action-network evaluations.

\section{Method}
\label{sec:method}

\method translates the human-inspired principle of settling the next action before committing into three choices: assess the next execution window, retain a minimum budget determined by its action phase, and terminate denoising when recent predictions agree. A history-based residual then compensates for omitted refinement (Figure~\ref{fig:method-overview}). The model weights, visual conditioning, action-chunk length, and execution-window length remain fixed.

\subsection{Execution-Window Formulation}
\label{sec:setup}

Given RGB observations $o_t$, instruction $c$, and proprioception $q_t$ at time $t$, the frozen policy predicts $A_t\in\mathbb R^{L\times d_a}$, where $L$ is the chunk length and $d_a$ the action dimension. The controller executes the first $H$ actions before observing and replanning; these define the \emph{execution window}. We adapt the original denoising budget $K_{\max}$ while keeping the action representation and $L,H$ fixed. We formulate the geometric tests using LIBERO's increment actions~\cite{yuan2026fastwam} and extend them to joint-space predictions below; $\mathcal C$ indexes continuous action channels.

For one policy call, we omit $t$ from action estimates. Index $k$ denotes the current denoising step, $j$ a prediction step, and $i$ a position within the chunk: $\Ahat_i^{(j)}$ is action $i$ predicted at step $j$. Given noisy state $x_k\in\mathbb R^{L\times d_a}$ and noise level $\sigma_k$, the frozen network with parameters $\theta$ yields
\begin{equation}
\Ahat^{(k)}=x_k-\sigma_kv_k,\qquad
v_k=v_\theta(x_k,\sigma_k;o_t,c,q_t).
\label{eq:clean}
\end{equation}
Here $v_k$ is the flow velocity, not physical robot velocity. Each evaluation predicts all $L$ actions; the gate reads only $\Ahat_{1:H}^{(j)}$ for the three latest \emph{uncorrected} estimates, indexed by $\mathcal J_k=\{k-2,k-1,k\}$. Candidate exits have this history available. Continuing steps retain the original schedule and updates; compensation follows the exit decision (Section~\ref{sec:correction}).

\subsection{Execution-Aware Adaptive Denoising}
\label{sec:consistency}

\paragraph{Execution-window consistency.}
Small motion differences can accumulate, while matching endpoints can conceal intermediate deviations. We compare cumulative commands at every window prefix, together with discrete command agreement. A fixed denormalizer and controller map $\mathcal D$ decode $\Ahat_i^{(j)}$ into translation $u_{p,i}^{(j)}\in\mathbb R^3$, axis-angle rotation $u_{r,i}^{(j)}\in\mathbb R^3$, and signed gripper margin $g_i^{(j)}\in\mathbb R$ before binarization. For $j\in\mathcal J_k$ and $i\le H$, define
\begin{equation}
\begin{aligned}
P_i^{(j)}&=\sum_{m=1}^{i}u_{p,m}^{(j)},\\
R_i^{(j)}&=\exp\!\left([u_{r,i}^{(j)}]_\times\right)R_{i-1}^{(j)},\quad R_0^{(j)}=I_3.
\end{aligned}
\label{eq:commands}
\end{equation}
$P_i^{(j)}\in\mathbb R^3$ and $R_i^{(j)}\in\SO$ are cumulative translation and rotation through action $i$; $m$ indexes the summed actions. The skew-symmetric matrix $[u]_\times$ and matrix exponential convert an axis-angle increment into a rotation; $I_3$ is the identity. Left multiplication follows LIBERO's world-frame convention.

Comparing predictions $j,\ell$ at matching positions gives
\begin{equation}
\begin{aligned}
E_p^{(k)}&=\max_{\substack{j<\ell,\ j,\ell\in\mathcal J_k\\1\le i\le H}}
\|P_i^{(j)}-P_i^{(\ell)}\|_2,\\
E_r^{(k)}&=\max_{\substack{j<\ell,\ j,\ell\in\mathcal J_k\\1\le i\le H}}
d_{\SO}(R_i^{(j)},R_i^{(\ell)}),\\
S_k&=\max\!\left(E_p^{(k)}/s_p,\ E_r^{(k)}/s_r\right).
\end{aligned}
\label{eq:discrepancy}
\end{equation}
Here $\|\cdot\|_2$ is the Euclidean norm and $d_{\SO}$ the relative rotation angle. Fixed scales $s_p,s_r>0$ are the Euclidean norms of the controller's per-channel maximum absolute translation and rotation amplitudes. Thus, $S_k\le\lambda$ requires both normalized discrepancies to satisfy the offline-calibrated, frozen threshold $\lambda$. These comparisons measure agreement under ideal command composition, without observing future motion.

Agreement on continuous motion must also preserve discrete opening and closing decisions. At each position $i\le H$, the margins $\{g_i^{(j)}:j\in\mathcal J_k\}$ must have the same nonzero sign and satisfy
\begin{equation}
|g_i^{(k)}|>
\max_{j\in\mathcal J_k}g_i^{(j)}-\min_{j\in\mathcal J_k}g_i^{(j)}.
\label{eq:gripper}
\end{equation}
The current distance from the switching threshold must exceed the variation across predictions. Set $G_k=1$ if both tests hold at every position, and $0$ otherwise. This compares predictions at matching positions: within-window opening or closing is allowed when its location agrees across estimates.

\paragraph{Action-phase constraints.}
Window consistency permits an exit only after the minimum budget for the action phase has been reached. We determine this phase from the predicted commands. For prediction $j$, define net displacement $d_j$, accumulated rotation $r_j$, and straightness $\rho_j$:
\begin{equation}
\begin{aligned}
d_j&=\|P_H^{(j)}\|_2,\qquad
r_j=\sum_{i=1}^{H}\|u_{r,i}^{(j)}\|_2,\\
\rho_j&=\frac{d_j}{\max(\sum_{i=1}^{H}\|u_{p,i}^{(j)}\|_2,\epsilon)}.
\end{aligned}
\label{eq:phase-features}
\end{equation}
$\epsilon>0$ prevents division by zero; $\rho_j$ compares net displacement with path length. Assign the smooth-transfer label $\chi_j=1$ when $d_j\ge d_0$, $\rho_j\ge\rho_0$, $r_j\le r_0$, and the gripper sign does not change within the window; otherwise $\chi_j=0$. The thresholds $d_0,\rho_0,r_0$ are fixed. Unlike $G_k$, this checks gripper changes \emph{along one sequence}: an agreed switch can pass $G_k$ but belongs to the other phase. Phase agreement is $C_k=\ind[\chi_{k-2}=\chi_{k-1}=\chi_k]$, where $\ind[\cdot]$ equals one when its condition holds and zero otherwise.

The phase labels constrain the denoising budget. Let $K_{\mathrm{tr}}\le K_{\mathrm{oth}}<K_{\max}$ be the minimum budgets for smooth transfer and other phases. Set $K_{\min}(1)=K_{\mathrm{tr}}$ and $K_{\min}(0)=K_{\mathrm{oth}}$. The gate is
\begin{equation}
B_k=\ind[S_k\le\lambda]G_kC_k\ind[k\ge K_{\min}(\chi_k)].
\label{eq:gate}
\end{equation}
For candidate steps $\mathcal E=\{K_{\mathrm{tr}},\ldots,K_{\max}-1\}$ and finite predictions, the stopping step is
\begin{equation}
k^\star=\min\bigl(\{k\in\mathcal E:B_k=1\}\cup\{K_{\max}\}\bigr).
\label{eq:stopping}
\end{equation}
If no candidate passes, the original full-budget solve completes.

For RoboTwin 2.0 and ARX, forward kinematics maps each arm's joint predictions to end-effector poses. We compare these poses at matching window positions, taking the maximum translation and rotation discrepancy across both arms. Both grippers must pass the consistency test. The smooth-transfer label requires both arms to satisfy the phase conditions; otherwise the larger minimum budget applies.

\subsection{History-Based Residual Compensation}
\label{sec:correction}

Recent predictions may agree before reaching the full-budget endpoint. We use their successive changes to estimate the remaining residual after an early exit. Define $\Delta_k=\Ahat^{(k)}-\Ahat^{(k-1)}$; $\Delta_k$ and $\Delta_{k-1}$ provide two directions of recent refinement. For each window position $i\le H$ and continuous channel $a\in\mathcal C$, the correction in normalized action units is
\begin{equation}
\begin{aligned}
z_{i,a}^{(k)}&=\beta_{k,1,a}\Delta_{k,i,a}+
\beta_{k,2,a}\Delta_{k-1,i,a},\\
\delta A_{i,a}^{(k)}&=\clip(z_{i,a}^{(k)},-\delta_{\max},\delta_{\max}).
\end{aligned}
\label{eq:correction}
\end{equation}
The frozen coefficients depend on exit step and channel and are shared across window positions; $\clip$ bounds each component by $\delta_{\max}$. For $k^\star<K_{\max}$, we return
\begin{equation}
A^{\mathrm{out}}_{i,a}=\begin{cases}
\Ahat_{i,a}^{(k^\star)}+\delta A_{i,a}^{(k^\star)}, & i\le H,\ a\in\mathcal C,\\
\Ahat_{i,a}^{(k^\star)}, & \text{otherwise}.
\end{cases}
\label{eq:output}
\end{equation}
Only continuous window channels are corrected; gripper commands and the tail remain unchanged. Correction follows acceptance of the uncorrected prediction and never feeds back into the gate. Full-budget calls return the native endpoint $x_{K_{\max}+1}$ directly. Compensation requires no additional action-network evaluations.

Offline fitting maps these two historical changes to the residual. For each fitting input, we record intermediate estimates and the native full-budget output $A^{\mathrm T}=x_{K_{\max}+1}$ from one frozen Fast-WAM run, sharing the observation and initial noise. The frozen gate identifies the first eligible exit $k^\star<K_{\max}$; the offline run continues to obtain $A^{\mathrm T}$. For a fixed exit step $k$ and channel $a$, each row of $X\in\mathbb R^{N\times2}$ contains $(\Delta_{k,i,a},\Delta_{k-1,i,a})$, with target $y_n=A^{\mathrm T}_{i,a}-\Ahat^{(k)}_{i,a}$. Here $n$ indexes the $N$ rows pooled across fitting inputs with $k^\star=k$ and positions $i\le H$. We solve
\begin{equation}
\begin{aligned}
\hat\beta=\arg\min_{\beta\in\mathbb R^2}\;&\|X\beta-y\|_2^2\\
&+\alpha\beta^\top D\beta+\eta\|\beta\|_2^2.
\end{aligned}
\label{eq:ridge}
\end{equation}
Here $D$ is diagonal, with entries taken from the diagonal of $X^\top X$ and floored at a positive value; $\alpha$ controls this scale-dependent penalty and $\eta$ stabilizes the solve. The regression has no intercept. Clipping and then shrinking $\hat\beta$ yields the deployed pair $(\beta_{k,1,a},\beta_{k,2,a})$; this coefficient clipping is separate from the output bound $\delta_{\max}$. Steps with too few distinct fitting inputs use coefficients pooled across exit steps. Online inference uses only the frozen coefficients and observed prediction history.

\subsection{Budget-Calibrated Inference}
\label{sec:configuration}

We calibrate $\lambda$ to a prescribed mean denoising budget, with equal weight assigned to each trajectory group. Among candidate thresholds, we select the one whose attained budget is closest to the target, breaking ties toward smaller thresholds. Independent checking groups validate the frozen threshold without reselection. We then fit the residual coefficients with this gate fixed (Section~\ref{sec:correction}). Fitting, configuration selection, and checking use distinct trajectory seeds and deduplicated inputs; coefficient selection uses full-budget reference errors.

At deployment, the threshold and residual coefficients remain fixed. Each policy call uses the current observations with full visual and text encoding.

\section{Experiments}
\label{sec:experiments}

\begin{table*}[t]
\centering
\caption{\textbf{LIBERO success rates (\%).} $^{\dagger}$Fast-WAM evaluated under the same settings as \method. Other baseline scores are from Fast-WAM~\cite{yuan2026fastwam}. PT.: embodied pretraining.}
\label{tab:libero}
\small
\begin{tabular*}{\textwidth}{@{\extracolsep{\fill}}lcccrrrrr@{}}
\toprule
Method & Type & Year & PT. & Spatial & Object & Goal & Long & Average$\uparrow$\\
\midrule
OpenVLA~\cite{kim2024openvla} & VLA & 2025 & Yes & 84.7 & 88.4 & 79.2 & 53.7 & 76.5\\
$\pi_0$~\cite{black2025pi0} & VLA & 2025 & Yes & 96.8 & 98.8 & 95.8 & 85.2 & 94.1\\
$\pi_{0.5}$~\cite{black2025pi05} & VLA & 2025 & Yes & 98.8 & 98.2 & 98.0 & 92.4 & 96.9\\
LingBot-VA~\cite{li2026lingbotva} & WAM & 2026 & Yes & 98.5 & 99.6 & 97.2 & 98.5 & 98.5\\
Motus~\cite{bi2026motus} & WAM & 2026 & Yes & 96.8 & 99.8 & 96.6 & 97.6 & 97.7\\
\midrule
Fast-WAM$^{\dagger}$ & WAM & 2026 & No & 97.2 & 99.8 & 96.4 & 94.6 & 97.0\\
\rowcolor{myblue!18} \textbf{\method (Ours)} & WAM & -- & No & 97.4 & 99.4 & 97.4 & 94.0 & 97.1\\
\bottomrule
\end{tabular*}
\end{table*}

\begin{table}[t]
\centering
\caption{\textbf{RoboTwin 2.0 success rates (\%).} $^{\dagger}$Fast-WAM evaluated under the same settings as \method. Other baseline scores are from Fast-WAM~\cite{yuan2026fastwam}. PT.: embodied pretraining. $^{\ddagger}$Clean only.}
\label{tab:robotwin}
\small
\setlength{\tabcolsep}{2pt}
\begin{tabular*}{\columnwidth}{@{\extracolsep{\fill}}lcrrr@{}}
\toprule
Method & PT. & Clean$\uparrow$ & Random$\uparrow$ & Avg.$\uparrow$\\
\midrule
$\pi_0$~\cite{black2025pi0} & Yes & 65.9 & 58.4 & 62.2\\
$\pi_{0.5}$~\cite{black2025pi05} & Yes & 82.7 & 76.8 & 79.8\\
Motus~\cite{bi2026motus} & Yes & 88.7 & 87.0 & 87.8\\
Motus (Wan2.2) & No & 77.6 & 77.0 & 77.3\\
LingBot-VA~\cite{li2026lingbotva} & Yes & 92.9 & 91.5 & 92.2\\
LingBot-VA (Wan2.2) & No & 80.6 & -- & 80.6$^{\ddagger}$\\
Fast-WAM~\cite{yuan2026fastwam} & No & 91.9 & 91.8 & 91.8\\
\midrule
Fast-WAM~\cite{yuan2026fastwam}$^{\dagger}$ & No & 91.8 & 91.0 & 91.4\\
\rowcolor{myblue!18}\textbf{\method (Ours)} & No & 91.7 & 91.1 & 91.4\\
\bottomrule
\end{tabular*}
\end{table}

\subsection{Experimental Setup}
\label{sec:experiment-setup}

\paragraph{Benchmarks.}
We evaluate on LIBERO~\cite{liu2023libero} and RoboTwin 2.0~\cite{chen2026robotwin2}, following the evaluation protocol of Fast-WAM~\cite{yuan2026fastwam}. We use four LIBERO evaluation suites (Spatial, Object, Goal, and Long), with 10 tasks each. We run 500 episodes per suite, totaling 2,000 episodes per method. On RoboTwin 2.0, we run 5,000 episodes under each of the Clean and Random conditions. We report success rates for each suite or condition and their average. Tables~\ref{tab:libero} and~\ref{tab:robotwin} also include baseline results reported by Fast-WAM.

\paragraph{Implementation.}
Fast-WAM and \method use the same official checkpoint~\cite{yuan2026fastwam} for each benchmark, with frozen model weights and an action-chunk length of $L=32$. LIBERO uses two camera views and executes $H=10$ actions before replanning; RoboTwin 2.0 uses three views and $H=24$. We fit residual coefficients offline for each benchmark and fix them during evaluation.

\paragraph{Timing protocol.}
For the fixed-observation timing in Table~\ref{tab:latency}, we measure mean whole-policy inference time per action chunk, using identical hardware and inputs for both methods within each benchmark. LIBERO timing uses an NVIDIA A800 80GB and 120 initial observations, each repeated three times. RoboTwin 2.0 timing uses 100 initial observations, each repeated six times. The timed pipeline includes input processing, text and visual encoding, action denoising, and action decoding. For \method, it also includes geometric computation (including forward kinematics on RoboTwin 2.0), gating, residual compensation, and execution overhead. RoboTwin 2.0 timing ends after the output is transferred to the CPU. Measurements follow compilation and graph capture.

\begin{figure*}[t]
\centering
\includegraphics[width=\textwidth]{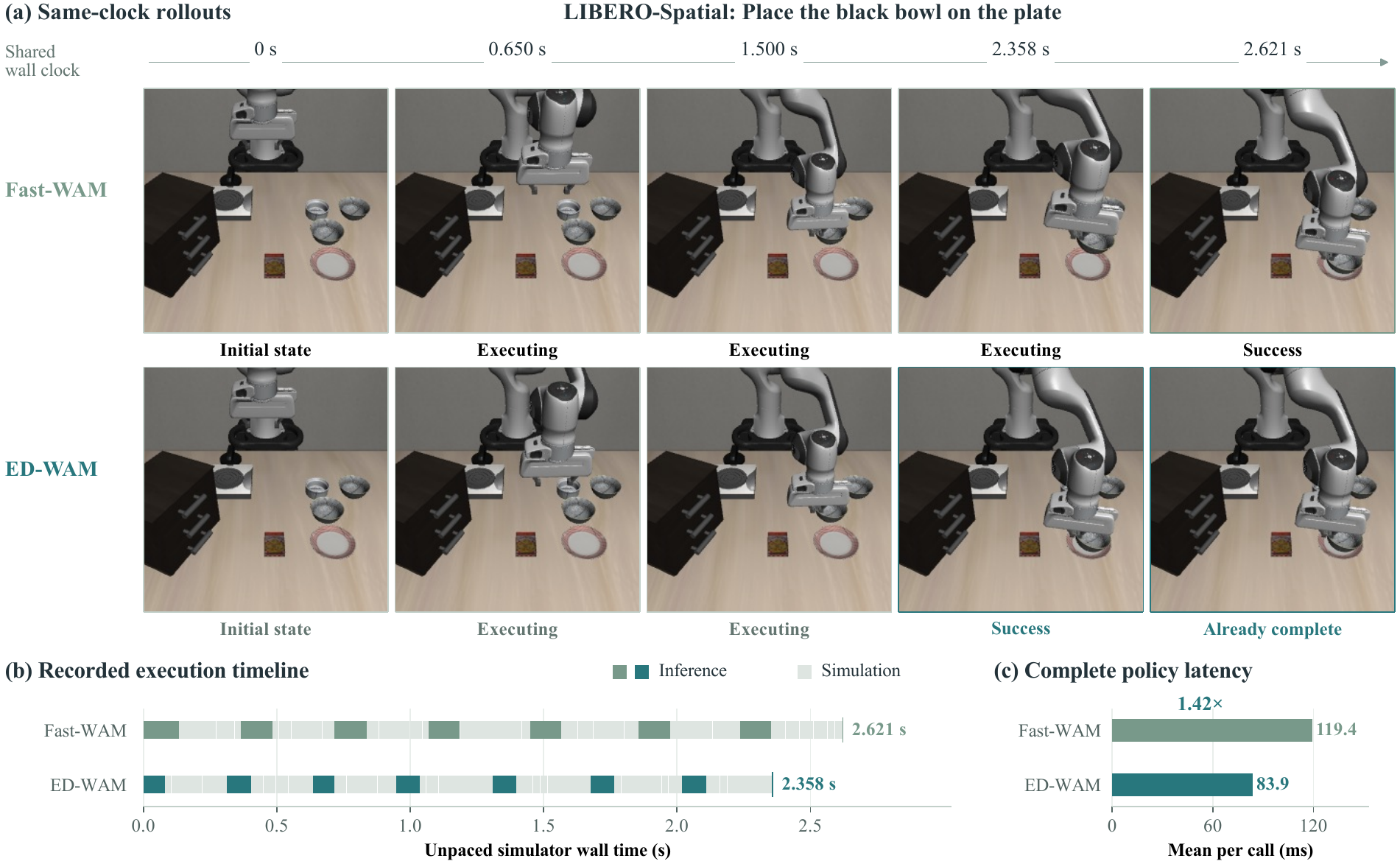}
\caption{\textbf{Closed-loop execution on LIBERO.} (a) Snapshots at shared wall-clock times show successful bowl placement from matched initial simulator states. (b) The recorded timeline separates policy inference from simulation and rendering. (c) Mean complete-policy latency over the inputs encountered in a timing study of 200 episodes per method. Rollout times measure unpaced simulator program runtime, excluding initialization and warm-up.}
\label{fig:libero_closed_loop_visual}
\end{figure*}

\begin{figure}[t]
\centering
\includegraphics[width=\columnwidth]{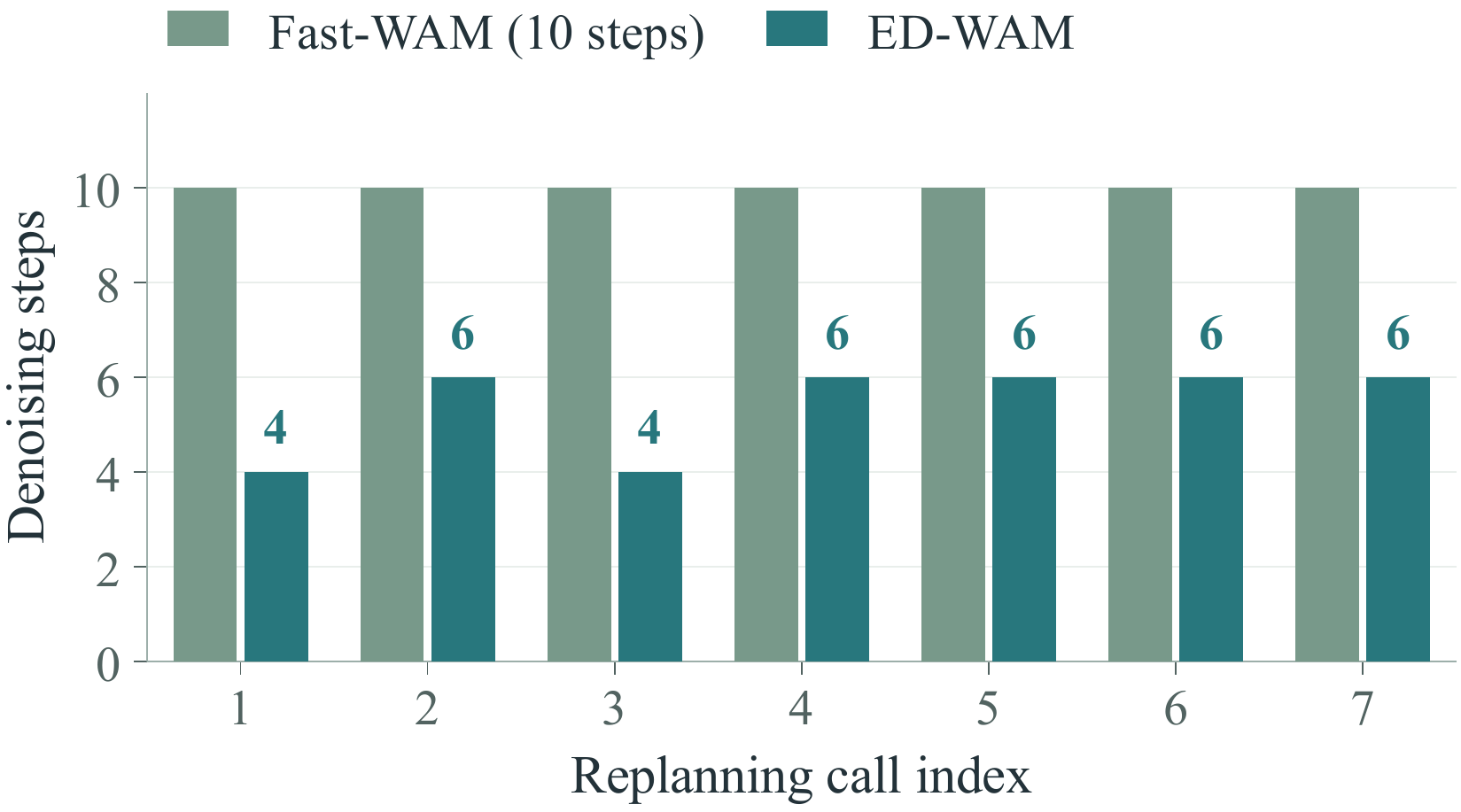}
\caption{\textbf{Denoising evaluations per replan.} Budgets for the episode in Figure~\ref{fig:libero_closed_loop_visual}. Fast-WAM uses ten evaluations per call, while \method uses four or six. Both methods complete the task in seven policy calls.}
\label{fig:libero_denoising_counts}
\end{figure}

\subsection{Results on LIBERO}
\label{sec:libero-results}

\method achieves 97.1\% average success on LIBERO, compared with 97.0\% for Fast-WAM under the same settings (Table~\ref{tab:libero}). The largest gain is on Goal, where success increases from 96.4\% to 97.4\%. Spatial also improves, from 97.2\% to 97.4\%. Object decreases from 99.8\% to 99.4\%, while Long decreases from 94.6\% to 94.0\%. Object remains the highest-scoring suite for both methods, while Long has the lowest success rate. Average success remains close to the full-budget baseline while mean inference time falls from 121.4 to 73.6\,ms (Table~\ref{tab:latency}). This 39.4\% reduction includes visual, text processing and action generation.

\subsection{Results on RoboTwin 2.0}
\label{sec:robotwin-results}

RoboTwin 2.0 evaluates bimanual manipulation under Clean and Random conditions, with domain randomization covering clutter, lighting, backgrounds, tabletop height, and language instructions~\cite{chen2026robotwin2}. Fast-WAM and \method use the same RoboTwin checkpoint.

Table~\ref{tab:robotwin} reports 91.4\% overall success for both methods across 10,000 episodes each. \method achieves 91.7\% on Clean and 91.1\% on Random, compared with 91.8\% and 91.0\% for Fast-WAM. Differences are at most 0.1 percentage points in each condition. The drop from Clean to Random is 0.6 percentage points for \method and 0.8 for Fast-WAM, indicating that success under randomized conditions remains close to the full-budget baseline.

RoboTwin also changes the scope of the stopping decision: the controller executes 24 of the 32 predicted actions before replanning, compared with 10 on LIBERO. Recent predictions must therefore agree on each arm's end-effector geometry and gripper commands over a longer window. The comparable success rates support applying execution-window consistency across both action representations and horizons, with benchmark-specific residual coefficients.

\subsection{Inference Efficiency}
\label{sec:inference-efficiency}

Table~\ref{tab:latency} reports mean whole-policy inference time per action chunk on fixed initial observations. \method reduces latency from 121.4 to 73.6\,ms on LIBERO and from 487.8 to 138.0\,ms on RoboTwin 2.0, yielding $1.7\times$ and $3.5\times$ speedups. These gains accompany comparable aggregate success on both benchmarks (Tables~\ref{tab:libero} and~\ref{tab:robotwin}). These measurements cover the complete inference pipeline. Section~\ref{sec:residual-ablation} ablates the effect of residual compensation.

\begin{table}[t]
\centering
\caption{\textbf{Policy inference on fixed initial observations.} Time is the mean per action chunk; speedup is relative to Fast-WAM.}
\label{tab:latency}
\small
\begin{tabular*}{\columnwidth}{@{\extracolsep{\fill}}lrr@{}}
\toprule
Method & Mean time (ms)$\downarrow$ & Speedup$\uparrow$\\
\midrule
\multicolumn{3}{@{}l}{\textit{LIBERO}~\cite{liu2023libero}}\\
Fast-WAM & 121.4 & $1.0\times$\\
\rowcolor{myblue!18} \textbf{\method (Ours)} & \textbf{73.6} & $\mathbf{1.7\times}$\\
\midrule
\multicolumn{3}{@{}l}{\textit{RoboTwin 2.0}~\cite{chen2026robotwin2}}\\
Fast-WAM & 487.8 & $1.0\times$\\
\rowcolor{myblue!18} \textbf{\method (Ours)} & \textbf{138.0} & $\mathbf{3.5\times}$\\
\bottomrule
\end{tabular*}
\end{table}

\begin{figure*}[t]
\centering
\includegraphics[width=\textwidth]{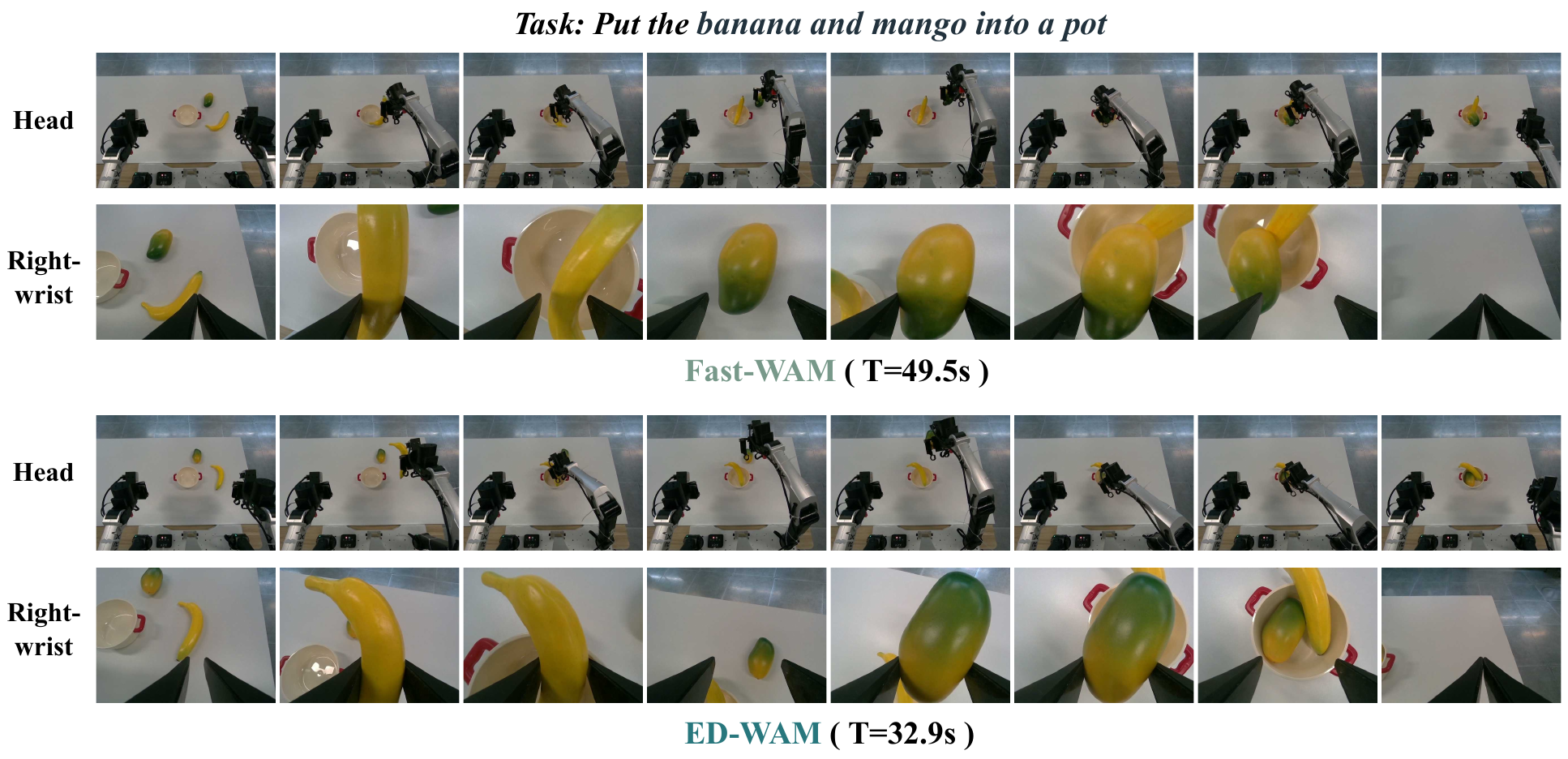}
\caption{\textbf{Real-robot execution on an ARX platform.} Head and right-wrist views show successful banana and mango placement. Fast-WAM (top) completes the task in 49.5\,s; \method (bottom) takes 32.9\,s.}
\label{fig:real_robot_execution}
\end{figure*}

\subsection{Closed-Loop Execution}
\label{sec:closed-loop-execution}

Figure~\ref{fig:libero_closed_loop_visual} shows both methods successfully placing the bowl on the plate from matched initial simulator states. \method completes this rollout in 2.358\,s, compared with 2.621\,s for Fast-WAM, reducing program runtime by 10.0\%. The recorded timeline separates policy inference from simulation and rendering, showing shorter inference intervals for \method.

Figure~\ref{fig:libero_denoising_counts} resolves the same episode into seven replanning calls per method. Fast-WAM uses ten denoising evaluations at every call, whereas \method uses four or six, totaling 38 instead of 70, a 45.7\% reduction. These varying budgets preserve successful execution in this example. The smaller reduction in rollout time reflects costs beyond action denoising, including visual conditioning, simulation, and rendering. Across a separate study of 200 episodes per method, mean complete-policy latency decreases from 119.4 to 83.9\,ms, a $1.42\times$ speedup on inputs encountered during closed-loop execution. Rollout times measure unpaced simulator program runtime, excluding initialization and warm-up.

\subsection{Ablation Studies}
\label{sec:residual-ablation}

\paragraph{Residual compensation.}
Table~\ref{tab:residual-ablation} isolates residual compensation on RoboTwin 2.0 with the gate and inference implementation fixed. Compensation raises success from 90.8\% to 91.4\% over 10,000 episodes per configuration, while mean whole-policy inference time increases from 137.8 to 138.0\,ms. This 0.6-point gain supports using denoising history to recover omitted refinement with little additional computation.

\begin{table}[t]
\centering
\caption{\textbf{Residual compensation on RoboTwin 2.0.}
The gate and inference implementation are fixed. Time denotes mean whole-policy latency per action chunk.}
\label{tab:residual-ablation}
\small
\begin{tabular*}{\columnwidth}{@{\extracolsep{\fill}}lrr@{}}
\toprule
Configuration & Success (\%)$\uparrow$ & Mean time (ms)$\downarrow$\\
\midrule
w/o compensation & 90.8 & \textbf{137.8}\\
\rowcolor{myblue!18} \textbf{\method(Ours)} & \textbf{91.4} & 138.0\\
\bottomrule
\end{tabular*}
\end{table}

\begin{table}[t]
\centering
\caption{\textbf{Denoising budgets on RoboTwin 2.0.}
All configurations include residual compensation and use the same execution optimizations. Time denotes mean whole-policy latency.}
\label{tab:budget-ablation}
\small
\begin{tabular*}{\columnwidth}{@{\extracolsep{\fill}}lrr@{}}
\toprule
Configuration & Success (\%)$\uparrow$ & Mean time (ms)$\downarrow$\\
\midrule
Fixed $K=4$ & 82.8 & \textbf{105.6}\\
Fixed $K=6$ & 87.4 & 143.0\\
Fixed $K=8$ & 89.6 & 178.6\\
\rowcolor{myblue!18} \textbf{\method(Ours)} & \textbf{91.4} & 138.0\\
\bottomrule
\end{tabular*}
\end{table}

\paragraph{Denoising budget.}
Table~\ref{tab:budget-ablation} compares fixed denoising budgets with adaptive allocation on RoboTwin 2.0. All configurations retain residual compensation and the same execution optimizations. Increasing the fixed budget from four to eight steps raises success from 82.8\% to 89.6\%, while mean whole-policy latency increases from 105.6 to 178.6\,ms. At a latency close to the six-step configuration, \method achieves 91.4\% success, a gain of 4.0 percentage points. It also exceeds the eight-step configuration by 1.8 points while reducing latency by 22.7\%. These results support allocating refinement according to prediction stability: \method can exit when the execution window stabilizes while retaining further denoising for predictions that have not passed the gate.

\Needspace{13\baselineskip}
\subsection{Real-Robot Execution}
\label{sec:real-robot-execution}
We deploy both methods on an ARX master--slave robotic-arm platform to place a banana and a mango into a pot. Figure~\ref{fig:real_robot_execution} shows grasping, transfer, and placement from head and right-wrist cameras. Both displayed trials succeed. \method completes the task in 32.9\,s versus 49.5\,s for Fast-WAM, saving 16.6\,s (33.5\%). Measured from task start to success, these times include arm motion and object interaction, demonstrating shorter task execution.

\section{Conclusion}
\label{sec:conclusion}
We presented \method, an execution-aware adaptive denoising method for frozen world action models. The stopping decision focuses on the actions to be executed before the next observation: geometric and discrete-command consistency assess their stability, while action-phase constraints retain a minimum refinement budget. History-based residual compensation then corrects the selected continuous commands without another network evaluation. This design adapts computation across replans without retraining the base policy. The complete implementation achieves $1.7\times$ and $3.5\times$ mean whole-policy speedups on LIBERO and RoboTwin 2.0 with comparable success. The illustrated ARX trial completes the physical task in 33.5\% less time.

\FloatBarrier
\section*{LLM Usage Statement}
ChatGPT and Codex (OpenAI) assisted with manuscript drafting and revision, organizing and refining the exposition of the author-provided method and results, literature discovery and reference checking, method-figure generation and refinement, and LaTeX editing and PDF layout inspection. This assistance affected the title, Abstract, Introduction, Related Work, Method exposition, Experiments text and tables, and Conclusion. The experimental measurements were supplied by the authors; the tools did not run the reported robot evaluations. The authors retain responsibility for the final scientific claims, citations, and reported results.

{\small
\bibliographystyle{ieeenat_fullname}
\bibliography{main}
}

\end{document}